\documentclass[letterpaper]{article} 
\usepackage[preprint]{aaai2027} 
\usepackage[hyphens]{url} 
\usepackage{graphicx} 
\usepackage{natbib} 
\usepackage{caption} 
\usepackage{booktabs}
\usepackage{amsfonts}
\usepackage{amsmath}
\usepackage{microtype}

\title{Keeping Objects in Step: Coherent Query-State Advancement for Temporal Camera-Only 3D Detection}
\author{
    Han Li,
    Yi'ang Chen,
    Shiyu Liu,
    Binbin SONG,
    Kui Jiang
}
\affiliations{
    Harbin Institute of Technology\\
    Harbin, China
}

\begin{document}
\maketitle


\begin{abstract}
Temporal camera-only 3D detectors exploit historical information by propagating sparse object queries across frames. However, existing methods mainly encode object dynamics as conditioning signals, while the propagated reference point and its associated query states may remain inconsistent with the current frame. To address this issue, we propose \textbf{KOS}, a coherent query-state advancement framework for temporal camera-only 3D detection. KOS first employs a Prior-Residual Transition Estimator (PRTE), which combines a coordinate-aligned velocity--time prior, a
  query-dependent residual, and uncertainty-aware modulation to estimate a reliability-aware query-transition correction in the
  current ego frame. A Shared-Transition Coherent Update (STCU) module then advances the ego-aligned reference, recomputes its positional
  representation, and exposes the corrected reference as the common geometric anchor for feature sampling and reference-relative
  center regression. The host decoder subsequently refines this advanced historical prior using current-frame image evidence. On the nuScenes validation set, KOS improves StreamPETR by 2.43 NDS and 2.76 mAP, reaching 58.90 NDS and 49.63 mAP with only 3.4\% latency overhead, while also delivering consistent improvements on other sparse temporal detectors.
\end{abstract}

\begin{figure}[t]
  \centering
  \includegraphics[width=\linewidth]{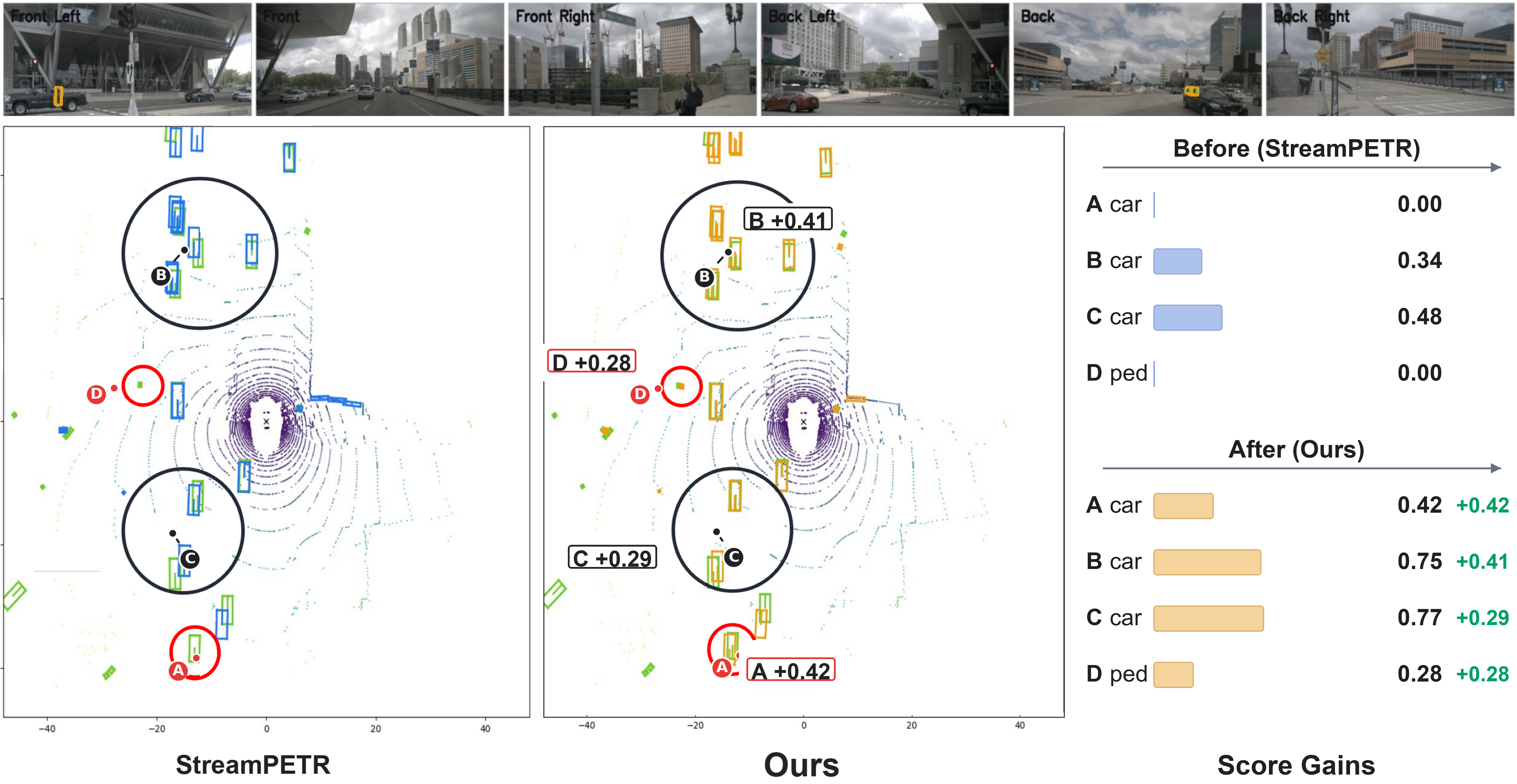}
  \caption{Qualitative comparison on a representative nuScenes scene. The top row shows the six surround-view images, while the bottom row compares the BEV detection results of StreamPETR and KOS. Green, blue, and orange boxes denote the ground truth, StreamPETR predictions, and KOS predictions, respectively. Black circles highlight improved localization under spatial ambiguity, while red circles indicate reduced localization errors for propagated moving objects. The right panel reports the corresponding confidence changes for objects A--D.}
  \label{fig:teaser}
\end{figure}

\section{Introduction}

Camera-only 3D object detection aims to estimate the categories, locations, dimensions, and orientations of surrounding objects from synchronized multi-view images. While recent multi-view detectors have achieved substantial progress~\cite{wang2022detr3d,liu2022petr,huang2021bevdet,li2022bevdepth}, accurately recovering 3D object states from images remains challenging due to depth ambiguity, occlusion, limited observations of distant objects, and the inability to estimate instantaneous velocity from static snapshots. Temporal information provides complementary geometric and motion cues, motivating subsequent methods to aggregate historical BEV representations~\cite{li2022bevformer,huang2022bevdet4d} or recurrently propagate sparse object representations across frames~\cite{lin2022sparse4d,liu2023sparsebev,wang2023streampetr}. In particular, object-query propagation maintains compact object-centric memories and incrementally refines historical hypotheses with current image observations, offering an effective balance between temporal modeling and computational efficiency. Beyond retaining useful historical context, this paradigm also requires the propagated object states to be properly advanced to the current time.

Existing query-propagation detectors have incorporated motion cues into temporal modeling. For instance, StreamPETR~\cite{wang2023streampetr} conditions propagated query representations on ego pose, temporal intervals, and estimated object velocities, enabling historical queries to encode object dynamics. However, these motion cues mainly modulate the query representation, while the propagated reference point is not explicitly advanced according to the independent motion of the corresponding object. Consequently, after ego-motion alignment, the reference point of an independently moving object may still lag behind its current location. Without explicitly advancing this geometric anchor, the feature-sampling reference, its positional representation, and the
  reference-relative regression prior can remain temporally misaligned with the current object location, allowing the resulting
  errors to persist through recurrent propagation.

A straightforward remedy is to advance propagated reference points using the estimated object velocity and temporal interval. However, a direct constant-velocity update can be unreliable because historical velocity estimates may contain errors, while real-world objects often exhibit acceleration, deceleration, and turning. A fully learned displacement offers greater flexibility, but lacks an explicit kinematic prior and may become unstable when historical observations are ambiguous. More importantly, updating the reference point without reconstructing its dependent representations can leave the positional conditioning and regression center anchor inconsistent with the advanced geometry. Reliable query-state advancement therefore requires a reliability-aware query-transition correction that combines a stable
  motion prior with data-driven correction, accounts for residual uncertainty, and exposes the resulting corrected geometric
  anchor to the dependent positional and regression pathways.

To address these challenges, we propose \textbf{KOS}, a coherent query-state advancement framework for temporal camera-only 3D detection. KOS first introduces a Prior-Residual Transition Estimator (PRTE), which combines a coordinate-aligned velocity--time prior
  with a query-dependent residual to estimate the query-transition correction of each propagated query. An uncertainty-aware
  modulation mechanism further attenuates unreliable residual corrections caused by noisy motion cues. A Shared-Transition Coherent Update (STCU) module first advances the ego-aligned reference and then reconstructs the
  positional representation from the corrected geometry. The same corrected reference is supplied to the host decoder and its
  reference-relative regression head as a common geometric anchor. KOS neither propagates an independent historical regression
  state nor introduces a transition-derived velocity residual; dimensions, orientation, and instantaneous velocity remain
  outputs of the original observation-conditioned host head. As qualitatively illustrated in Fig.~\ref{fig:teaser} and quantitatively verified on nuScenes, KOS improves StreamPETR by 2.43 NDS and 2.76 mAP with only 3.4\% additional latency, while also achieving improvements in our experiments with several host detectors.

Our main contributions are summarized as follows:
\begin{itemize}
    \item We distinguish motion-aware query encoding from coherent query-state advancement and propose \textbf{KOS}, which explicitly advances propagated object queries toward the current observation time before refinement.
    
    \item We introduce PRTE to estimate a reliability-aware query-transition correction by combining a coordinate-aligned
  velocity--time prior with a bounded learned residual, and develop STCU to use the resulting corrected reference as the common
  anchor for positional encoding, feature sampling, and reference-relative center regression.

    \item Extensive experiments demonstrate consistent improvements with limited latency overhead. KOS improves StreamPETR by 2.43 NDS and 2.76 mAP, while motion-specific analyses further verify its benefits for moving objects.
\end{itemize}

\section{Related Work}

\paragraph{Camera-only 3D detection.}
Camera-only 3D detectors generally follow either dense BEV representation or sparse object-query paradigms. Dense methods lift multi-view image features into a shared BEV space for spatial reasoning~\citep{philion2020lift,huang2021bevdet,li2022bevdepth,li2022bevformer}, whereas sparse methods associate object queries with explicit 3D reference geometry~\citep{wang2022detr3d,liu2022petr,liu2023petrv2,lin2022sparse4d,lin2023sparse4dv2,liu2023sparsebev}. Recent sparse detectors further improve query grounding through ray-aware modeling, long-range initialization, denoising, and object-wise positional encoding~\citep{chu2024rayformer,jiang2024far3d,liu2024raydn,hou2024open}. These advances mainly strengthen the spatial representation, initialization, and grounding of current-frame object queries. In contrast, \textbf{KOS} focuses on the temporal advancement of propagated queries by coherently updating their motion-sensitive states toward the current observation time, making it complementary to existing improvements in multi-view feature extraction and spatial query grounding.

\paragraph{Object-centric temporal modeling.}
Temporal camera-only detectors exploit historical information through either dense feature fusion or sparse object-state propagation. Dense approaches align and aggregate historical BEV representations~\citep{huang2022bevdet4d,park2022time}, whereas sparse approaches maintain compact object-centric memories and recurrently propagate historical queries across frames~\citep{lin2022sparse4d,lin2023sparse4dv2,wang2023streampetr}. Related tracking transformers also propagate object or track queries to preserve instance-level information over time~\citep{sun2020transtrack,meinhardt2021trackformer,zeng2021motr,zhang2022motrv2}. Subsequent camera-only detectors further improve the positional representation of propagated queries or extend object-centric memories to trajectory forecasting~\citep{ji2025ropetr,papais2025foresight}. These methods establish query propagation as an effective temporal representation, but object motion is commonly incorporated through motion-aware encoding or subsequent decoder refinement. In contrast, \textbf{KOS} explicitly estimates a query-transition correction before current-frame observation refinement, advances the
  propagated geometric reference, and reconstructs the dependent positional and regression pathways around the resulting
  corrected anchor.

\section{Method}

  \begin{figure*}[!t]
    \centering
    \includegraphics[width=0.98\textwidth]{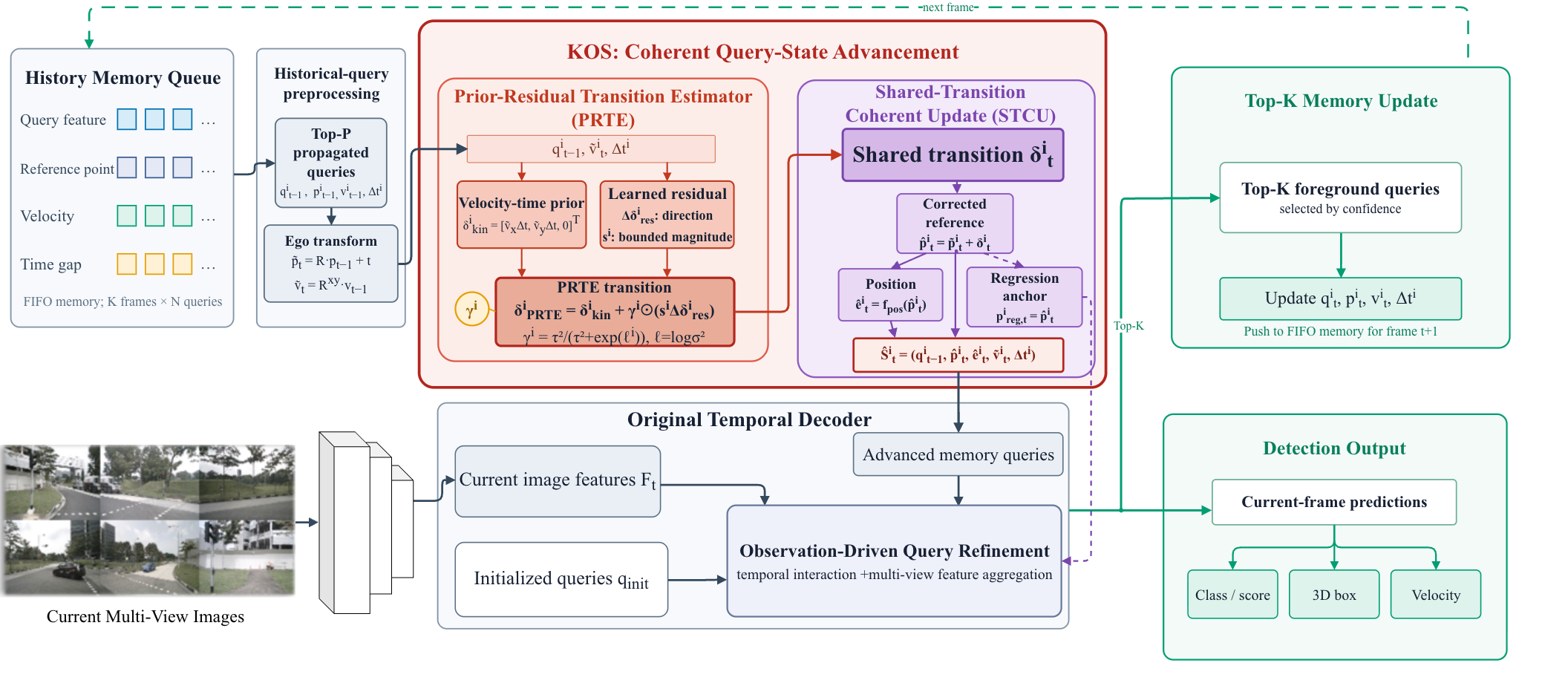}
    \caption{Overview of KOS. Historical references and velocities are transformed into the current ego frame. PRTE combines a
    velocity--time prior with an uncertainty-modulated residual. STCU advances the reference, recomputes its positional
    representation, and uses the corrected reference as the common decoder and regression anchor.}
    \label{fig:pipeline}
  \end{figure*}

  \subsection{Query-State Formulation}

  For propagated query $i$, the memory stores
  $\mathcal{M}_{t-1}^{i}
  =
  (\mathbf{q}_{t-1}^{i},
  \mathbf{p}_{t-1}^{i},
  \mathbf{v}_{t-1}^{i},
  \Delta t^{i})$,
  where $\mathbf{q}_{t-1}^{i}$ is the detached semantic feature,
  $\mathbf{p}_{t-1}^{i}\in\mathbb{R}^{3}$ is the metric reference,
  $\mathbf{v}_{t-1}^{i}\in\mathbb{R}^{2}$ is planar velocity, and
  $\Delta t^{i}>0$ is the memory age. Positional and regression
  features are not independently cached.

  Let
  $\mathcal{T}_{t-1\rightarrow t}^{\mathrm{ego}}
  =
  (\mathbf{R}_{t-1\rightarrow t},
  \mathbf{t}_{t-1\rightarrow t})$.
  The reference and velocity are transformed into the current ego
  frame as
  \begin{equation}
  \begin{aligned}
  \widetilde{\mathbf{p}}_{t}^{i}
  &=
  \mathbf{R}_{t-1\rightarrow t}\mathbf{p}_{t-1}^{i}
  +
  \mathbf{t}_{t-1\rightarrow t},\\
  \widetilde{\mathbf{v}}_{t}^{i}
  &=
  \mathbf{R}_{t-1\rightarrow t}^{xy}\mathbf{v}_{t-1}^{i}.
  \end{aligned}
  \end{equation}
  Translation acts only on position. KOS is applied to valid
  propagated queries and is disabled for newly initialized queries
  and the first frame of a scene.

  \subsection{Prior-Residual Transition Estimation}
  \label{sec:prte}

  PRTE predicts a transition in the metric current-ego frame. Its
  motion representation and constant-velocity prior are
  \begin{equation}
  \begin{aligned}
  \mathbf{h}_{t}^{i}
  &=
  \phi_{\mathrm{enc}}
  \left(
  \left[
  \mathbf{q}_{t-1}^{i},
  \operatorname{FE}(\widetilde{\mathbf{v}}_{t}^{i}/v_{0}),
  \operatorname{FE}(\Delta t^{i}/t_{0})
  \right]
  \right),\\
  \boldsymbol{\delta}_{\mathrm{kin}}^{i}
  &=
  \left[
  \widetilde v_{t,x}^{i}\Delta t^{i},
  \widetilde v_{t,y}^{i}\Delta t^{i},
  0
  \right]^{\mathsf T},
  \end{aligned}
  \end{equation}
  where $v_{0}$ and $t_{0}$ are fixed normalization constants.

  To preserve the original residual-scale structure while avoiding
  an unconstrained scale ambiguity, PRTE predicts a residual
  direction and a bounded magnitude:
  \begin{equation}
  \begin{aligned}
  \mathbf{u}_{t}^{i}
  &=
  \phi_{\mathrm{res}}(\mathbf{h}_{t}^{i}),\\
  \Delta\boldsymbol{\delta}_{\mathrm{res}}^{i}
  &=
  \frac{\mathbf{u}_{t}^{i}}
  {\max(\|\mathbf{u}_{t}^{i}\|_{2},\epsilon)},\\
  s^{i}
  &=
  s_{\max}
  \operatorname{sigmoid}
  \left(
  \phi_{\mathrm{scale}}(\mathbf{h}_{t}^{i})
  \right),\\
  \boldsymbol{\ell}^{i}
  &=
  \boldsymbol{\ell}_{\min}
  +
  (\boldsymbol{\ell}_{\max}-\boldsymbol{\ell}_{\min})
  \odot
  \operatorname{sigmoid}
  \left(
  \phi_{\mathrm{unc}}(\mathbf{h}_{t}^{i})
  \right),
  \end{aligned}
  \end{equation}
  where $\boldsymbol{\ell}^{i}=\log\boldsymbol{\sigma}_{i}^{2}$
  is the coordinate-wise residual log variance.

  The residual reliability and final transition are
  \begin{equation}
  \begin{aligned}
  \boldsymbol{\gamma}^{i}
  &=
  \frac{\tau^{2}}
  {\tau^{2}+\exp(\boldsymbol{\ell}^{i})},\\
  \boldsymbol{\delta}_{t}^{i}
  &=
  \boldsymbol{\delta}_{\mathrm{kin}}^{i}
  +
  \boldsymbol{\gamma}^{i}
  \odot
  \left(
  s^{i}
  \Delta\boldsymbol{\delta}_{\mathrm{res}}^{i}
  \right).
  \end{aligned}
  \end{equation}
  \paragraph{Transition semantics.}
  Both $\boldsymbol{\delta}_{\mathrm{kin}}^{i}$ and
  $s^{i}\Delta\boldsymbol{\delta}_{\mathrm{res}}^{i}$ are defined in the metric current-ego frame and have the same unit as the
  reference point. Since the stored velocity is planar, the $z$ component of $\boldsymbol{\delta}_{\mathrm{kin}}^{i}$ is set to
  zero, while the learned residual may correct vertical reference errors when supported by the historical query feature.
  Normalizing $\Delta\boldsymbol{\delta}_{\mathrm{res}}^{i}$ and bounding $s^{i}$ make them respectively represent residual
  direction and magnitude, avoiding an unconstrained scale decomposition. Moreover, $\boldsymbol{\gamma}^{i}$ controls only this
  learned correction. A large predictive variance therefore makes the estimate approach the coordinate-aligned kinematic prior
  rather than zero displacement.
  Thus, uncertainty modulates only the learned correction; high
  uncertainty falls back to the coordinate-aligned kinematic prior
  rather than zero motion.


\subsection{Shared-Transition Coherent Update}
  \label{sec:stcu}

  STCU uses the corrected reference as a common geometric anchor:
  \begin{equation}
  \begin{aligned}
  \widehat{\mathbf{p}}_{t}^{i}
  &=
  \widetilde{\mathbf{p}}_{t}^{i}
  +
  \boldsymbol{\delta}_{t}^{i},\\
  \widehat{\mathbf{e}}_{t}^{i}
  &=
  f_{\mathrm{pos}}
  \left(
  \operatorname{norm}(\widehat{\mathbf{p}}_{t}^{i}),
  \mathcal{T}_{t-1\rightarrow t}^{\mathrm{ego}},
  \Delta t^{i}
  \right).
  \end{aligned}
  \end{equation}
  Recomputing $\widehat{\mathbf{e}}_{t}^{i}$ avoids assuming that
  a nonlinear positional encoder is additive with respect to
  displacement.

  The propagated query is then refined by the host decoder:
  \begin{equation}
  \begin{aligned}
  \mathbf{z}_{t}^{i}
  &=
  \operatorname{Decoder}
  \left(
  \mathbf{q}_{t-1}^{i},
  \widehat{\mathbf{e}}_{t}^{i},
  \widehat{\mathbf{p}}_{t}^{i},
  \mathbf{F}_{t}
  \right),\\
  \widehat{\mathbf{b}}_{t}^{i}
  &=
  f_{\mathrm{reg}}
  \left(
  \mathbf{z}_{t}^{i};
  \widehat{\mathbf{p}}_{t}^{i}
  \right),\\
  \widehat{\mathbf{c}}_{t}^{i}
  &=
  \widehat{\mathbf{p}}_{t}^{i}
  +
  \Delta\mathbf{c}(\mathbf{z}_{t}^{i}).
  \end{aligned}
  \end{equation}
  Here, $\widehat{\mathbf{b}}_{t}^{i}$ is the current decoder
  output rather than a propagated regression memory. Dimensions,
  orientation, and instantaneous velocity remain outputs of the
  original host head; no transition-derived velocity residual is
  used.
\paragraph{State closure and decoder interface.}
  This formulation separates cached, derived, and predicted states. The historical semantic feature, metric reference, planar
  velocity, and temporal interval are retrieved from memory. In contrast, the positional state is deterministically
  reconstructed from the corrected reference, and $\widehat{\mathbf{b}}_{t}^{i}$ is produced by the current decoder rather than
  retrieved as a historical regression memory. Consequently, KOS does not require an otherwise undefined $\mathbf{b}_{t-1}^{i}$
  and does not translate the box center twice through both the reference and an unconstrained regression-feature projection. The
  shared transition is therefore geometric: it first determines $\widehat{\mathbf{p}}_{t}^{i}$, after which feature sampling,
  positional encoding, and reference-relative center regression consistently use this corrected anchor.
  After refinement, the top-$K$ outputs write
  $(\operatorname{detach}(\mathbf{q}_{t}^{i}),
  \mathbf{p}_{t}^{i},
  \mathbf{v}_{t}^{i},0)$
  back to memory. Positional and regression features are
  reconstructed at the next retrieval.

  \subsection{Model Optimization}
  \label{sec:optimization}

  Let $\mathcal{I}_{\mathrm{m}}$ denote matched propagated queries
  and $N_{\mathrm{m}}=|\mathcal{I}_{\mathrm{m}}|$. The transition
  and residual targets are
  \begin{equation}
  \begin{aligned}
  \boldsymbol{\delta}_{t}^{i,*}
  &=
  \mathbf{c}_{t}^{i,*}
  -
  \widetilde{\mathbf{p}}_{t}^{i},\\
  \mathbf{r}_{t}^{i,*}
  &=
  \boldsymbol{\delta}_{t}^{i,*}
  -
  \boldsymbol{\delta}_{\mathrm{kin}}^{i}.
  \end{aligned}
  \end{equation}
  The first target is a query-transition correction rather than a
  pure object-displacement target. Its reference and kinematic
  anchors are detached during target construction.
  When the corresponding previous-frame identity is available, the query-transition target can be decomposed as
  \begin{equation}
  \begin{aligned}
  \boldsymbol{\delta}_{t}^{i,*}
  =\;&
  \underbrace{
  \mathbf{c}_{t}^{i,*}
  -
  \mathcal{T}_{t-1\rightarrow t}^{\mathrm{ego}}
  \left(
  \mathbf{c}_{t-1}^{i,*}
  \right)
  }_{\text{physical displacement}}
  \\
  &+
  \underbrace{
  \mathcal{T}_{t-1\rightarrow t}^{\mathrm{ego}}
  \left(
  \mathbf{c}_{t-1}^{i,*}
  \right)
  -
  \widetilde{\mathbf{p}}_{t}^{i}
  }_{\text{historical localization correction}} .
  \end{aligned}
  \end{equation}
  The first term describes object displacement after ego-motion compensation, whereas the second term corrects the localization
  error inherited from the propagated query. Thus, $\boldsymbol{\delta}_{t}^{i,*}$ is intentionally supervised as a query-transition correction instead of being interpreted as pure physical motion. This distinction also prevents the interval-level
  quantity
  $\boldsymbol{\delta}_{t}^{i}/\Delta t^{i}$
  from being incorrectly used as an additive instantaneous-velocity prediction.

  With
  $\mathbf{r}_{t}^{i}
  =
  s^{i}\Delta\boldsymbol{\delta}_{\mathrm{res}}^{i}$,
  the heteroscedastic residual objective is
  \begin{equation}
  \mathcal{L}_{\mathrm{nll}}
  =
  \frac{1}{3N_{\mathrm{m}}}
  \sum_{i\in\mathcal{I}_{\mathrm{m}}}
  \sum_{d\in\{x,y,z\}}
  \frac{1}{2}
  \left[
  e^{-\ell_{d}^{i}}
  (r_{t,d}^{i}-r_{t,d}^{i,*})^{2}
  +
  \ell_{d}^{i}
  \right].
  \end{equation}
  We do not clip the likelihood or add a separate uncertainty
  penalty. The final gated transition is directly supervised by
  \begin{equation}
  \mathcal{L}_{\mathrm{final}}
  =
  \frac{1}{3N_{\mathrm{m}}}
  \sum_{i\in\mathcal{I}_{\mathrm{m}}}
  \left\|
  \boldsymbol{\delta}_{t}^{i}
  -
  \boldsymbol{\delta}_{t}^{i,*}
  \right\|_{1}.
  \end{equation}

  For valid unmatched propagated queries
  $\mathcal{I}_{\mathrm{bg}}$, we weakly suppress unconstrained
  residual corrections:
  \begin{equation}
  \mathcal{L}_{\mathrm{bg}}
  =
  \frac{1}{3N_{\mathrm{bg}}}
  \sum_{i\in\mathcal{I}_{\mathrm{bg}}}
  \left\|
  \boldsymbol{\gamma}^{i}
  \odot
  \left(
  s^{i}\Delta\boldsymbol{\delta}_{\mathrm{res}}^{i}
  \right)
  \right\|_{1},
  \end{equation}
  with $\mathcal{L}_{\mathrm{bg}}=0$ when
  $N_{\mathrm{bg}}=0$.

  The complete objective is
  \begin{equation}
  \mathcal{L}
  =
  \mathcal{L}_{\mathrm{StreamPETR}}
  +
  \lambda_{\mathrm{nll}}\mathcal{L}_{\mathrm{nll}}
  +
  \lambda_{\mathrm{final}}\mathcal{L}_{\mathrm{final}}
  +
  \lambda_{\mathrm{bg}}\mathcal{L}_{\mathrm{bg}}.
  \end{equation}
  $\mathcal{L}_{\mathrm{StreamPETR}}$ contains the unchanged
  classification, box-regression, annotated-velocity,
  decoder-auxiliary, and denoising losses. We use
  $\lambda_{\mathrm{nll}}=0.05$,
  $\lambda_{\mathrm{final}}=0.01$, and
  $\lambda_{\mathrm{bg}}=0.001$.

\begin{table*}[!t]
  \centering
  {\small
  \setlength{\tabcolsep}{2.8pt}
  \begin{tabular}{@{}lccccccccc@{}}
    \toprule
    Method & Backbone & Final size & NDS $\uparrow$ & mAP $\uparrow$ & mATE $\downarrow$ & mASE $\downarrow$ & mAOE $\downarrow$ & mAVE $\downarrow$ & mAAE $\downarrow$ \\
    \midrule
    Stream3DPPE~\citep{shu2023stream3dppe} & V2-99 & $320\times800$ & 58.50 & 50.00 & 0.565 & 0.261 & 0.376 & 0.251 & 0.200 \\
    QAF2D~\citep{ji2024qaf2d} & V2-99 & $320\times800$ & 58.60 & 50.00 & 0.561 & 0.261 & 0.369 & 0.251 & 0.196 \\
    FreqPDE~\citep{su2025freqpde} & V2-99 & $320\times800$ & 58.60 & 50.60 & 0.576 & 0.261 & 0.375 & 0.253 & 0.200 \\
    OPEN~\citep{hou2024open} & V2-99 & $320\times800$ & 61.30 & 52.10 & 0.525 & 0.256 & \textbf{0.281} & \textbf{0.216} & 0.199 \\
    Far3D~\citep{jiang2023far3dexpandinghorizonsurroundview} & V2-99 & $320\times800$ & 56.31 & 48.89 & 0.602 & 0.255 & 0.478 & 0.283 & 0.194 \\
    Far3D + KOS & V2-99 & $320\times800$ & 57.05 & 49.42 & 0.578 & 0.256 & 0.453 & 0.284 & 0.192 \\
    StreamPETR (Reproduced)~\citep{wang2023streampetr} & V2-99 & $320\times800$ & 56.47 & 46.87 & 0.612 & 0.260 & 0.392 & 0.239 & 0.192 \\
    StreamPETR + KOS & V2-99 & $320\times800$ & 58.90 & 49.63 & 0.561 & 0.253 & 0.361 & 0.237 & \textbf{0.179} \\
    RoPETR~\citep{ji2025ropetr} & V2-99 & $320\times800$ & 61.40 & 52.90 & 0.537 & 0.255 & 0.289 & 0.229 & 0.195 \\
    RoPETR + KOS & V2-99 & $320\times800$ & \textbf{62.32} & \textbf{54.32} & \textbf{0.519} & \textbf{0.252} & 0.284 & 0.236 & 0.193 \\
    \bottomrule
  \end{tabular}
  }
  \caption{Comparison on the nuScenes validation set under the matched V2-99 backbone and $320\times800$ input resolution. KOS is integrated into StreamPETR and RoPETR without changing their respective host configurations. The remaining results are taken from the corresponding papers, and OPEN follows its reported validation ablation setting.}
  \label{tab:matched-validation}
\end{table*}

\begin{table*}[!t]
  \centering
  {\small
  \setlength{\tabcolsep}{3.3pt}
  \begin{tabular}{@{}lcccccccc@{}}
    \toprule
    Speed group
    & \#GT
    & \multicolumn{3}{c}{StreamPETR}
    & \multicolumn{3}{c}{StreamPETR + KOS}
    & Vel. $\ell_2$ reduction $\uparrow$ \\
    \cmidrule(lr){3-5}
    \cmidrule(lr){6-8}
    &
    & R@2m (\%) $\uparrow$
    & Vel. $\ell_2$ $\downarrow$
    & Speed MAE $\downarrow$
    & R@2m (\%) $\uparrow$
    & Vel. $\ell_2$ $\downarrow$
    & Speed MAE $\downarrow$
    & \\
    \midrule
    All
    & 158,253
    & 72.46 & 0.3068 & 0.2549
    & 72.12 & 0.2852 & 0.2400
    & 0.0216 \\
    Static, $<0.2$ m/s
    & 102,675
    & 73.76 & 0.0849 & 0.0824
    & 73.55 & 0.0860 & 0.0838
    & -0.0011 \\
    Slow, $0.2$--$2.0$ m/s
    & 34,421
    & 69.35 & 0.5109 & 0.3687
    & 69.03 & 0.4793 & 0.3518
    & 0.0316 \\
    Fast, $\geq2.0$ m/s
    & 21,157
    & 71.16 & 1.0999 & 0.9417
    & 70.22 & 0.9871 & 0.8548
    & 0.1128 \\
    \bottomrule
  \end{tabular}
  }
  \caption{Motion-specific diagnostics on the nuScenes validation set. Ground-truth objects are grouped by global speed, and predictions are greedily matched within the same category using a 2 m center-distance threshold. The final column reports the reduction in velocity-vector $\ell_2$ error relative to StreamPETR. These diagnostic metrics are separate from the official nuScenes evaluation.}
  \label{tab:motion-diagnostics}
\end{table*}

\section{Experiments}

\subsection{Experimental Setup}

We evaluate KOS on the nuScenes dataset~\citep{caesar2020nuscenes} using the standard 700-scene training split and 150-scene validation split. We report the nuScenes Detection Score (NDS), mean average precision (mAP), and the official true-positive error metrics, including mATE, mASE, mAOE, mAVE, and mAAE.

Our controlled experiments use StreamPETR as the host detector with a VoVNet-99 backbone, a CPFPN neck, an input resolution of $320\times800$, 644 object queries, a memory length of 1024, 256 propagated queries, and a 24-epoch training schedule. The baseline and KOS variants use identical training and evaluation configurations, with KOS being the only architectural modification. Training is conducted on two NVIDIA RTX 3080 GPUs. Detailed implementation and profiling settings are provided in the supplementary material.

\subsection{Main Results on nuScenes}


Table~\ref{tab:matched-validation} compares KOS with representative temporal camera-only 3D detectors under the matched V2-99 backbone and $320\times800$ input resolution. When integrated into StreamPETR, KOS improves NDS from 56.47 to 58.90 and mAP from 46.87 to 49.63, corresponding to gains of 2.43 and 2.76 points, respectively. It also reduces mATE, mAOE, and mAVE, demonstrating improved localization and motion estimation.

KOS remains effective on the stronger RoPETR host, improving NDS from 61.40 to 62.32 and mAP from 52.90 to 54.32. Improvements are also observed in mATE, mASE, mAOE, and mAAE. Although mAVE slightly increases from 0.229 to 0.236, RoPETR with KOS achieves the highest NDS and mAP among the compared methods. These results demonstrate that coherent query-state advancement is complementary to different temporal query representations.

\begin{table}[t]
  \centering
  {\small
  \setlength{\tabcolsep}{2.4pt}
  \begin{tabular}{@{}lccccc@{}}
    \toprule
    Method
    & NDS $\uparrow$
    & mAP $\uparrow$
    & mATE $\downarrow$
    & mAOE $\downarrow$
    & mAVE $\downarrow$ \\
    \midrule
    Sparse4Dv2
    & 53.9
    & 43.9
    & 0.598
    & 0.475
    & 0.282 \\
    Sparse4Dv2 + KOS
    & \textbf{56.4}
    & \textbf{45.3}
    & \textbf{0.562}
    & \textbf{0.443}
    & \textbf{0.238} \\
    \bottomrule
  \end{tabular}
  }
  \caption{
  Generalization to Sparse4Dv2~\citep{lin2023sparse4dv2} on the nuScenes validation set.
  The baseline and KOS-enhanced variant use identical training
  and evaluation configurations.
  }
  \label{tab:sparse4dv2-kos}
\end{table}

\subsection{Generalization Across Detectors and Benchmarks}
\label{sec:generalization}

\paragraph{Generalization across host detectors.}
To evaluate whether KOS is tied to the primary StreamPETR host, we further integrate it into Sparse4Dv2, which adopts a different sparse temporal query-propagation framework. As shown in Table~\ref{tab:sparse4dv2-kos}, KOS improves Sparse4Dv2 from 53.9 to 56.4 NDS and from 43.9 to 45.3 mAP. It also reduces mATE, mAOE, and mAVE, demonstrating that coherent query-state advancement remains effective under a different temporal detector architecture. Together with the improvements obtained on StreamPETR and RoPETR in Table~\ref{tab:matched-validation}, these results show that KOS can be incorporated into multiple sparse temporal detectors without modifying their underlying feature extractors or decoder architectures.

\paragraph{Generalization across benchmarks.}
To further examine whether KOS remains effective beyond nuScenes, we conduct experiments on the Waymo Open Dataset using StreamPETR as the host detector. StreamPETR and its KOS-enhanced variant are independently trained on the official Waymo training split and evaluated on the validation split under identical backbone, input resolution, data augmentation, optimization schedule, and evaluation settings.

As shown in Table~\ref{tab:streampetr-waymo}, KOS consistently improves the overall Waymo detection metrics over the StreamPETR baseline. These results indicate that the proposed query-state advancement is not specific to the nuScenes data distribution or evaluation protocol and remains effective on a different autonomous-driving benchmark.

\begin{table}[t]
  \centering
  {\small
  \setlength{\tabcolsep}{5.35pt}
  \begin{tabular}{@{}lccc@{}}
    \toprule
    Method
    & mAPL $\uparrow$
    & mAP $\uparrow$
    & mAPH $\uparrow$ \\
    \midrule
    StreamPETR
    & 0.399
    & 0.553
    & 0.517 \\
    StreamPETR + KOS
    & \textbf{0.412}
    & \textbf{0.575}
    & \textbf{0.532} \\
    \bottomrule
  \end{tabular}
  }
  \caption{
  Cross-benchmark applicability on the Waymo validation set.
  StreamPETR and its KOS-enhanced variant are trained and evaluated
  under identical configurations.
  }
  \label{tab:streampetr-waymo}
\end{table}


\begin{figure*}[t]
  \centering
  \includegraphics[width=0.88\textwidth,trim=0 27 0 26,clip]{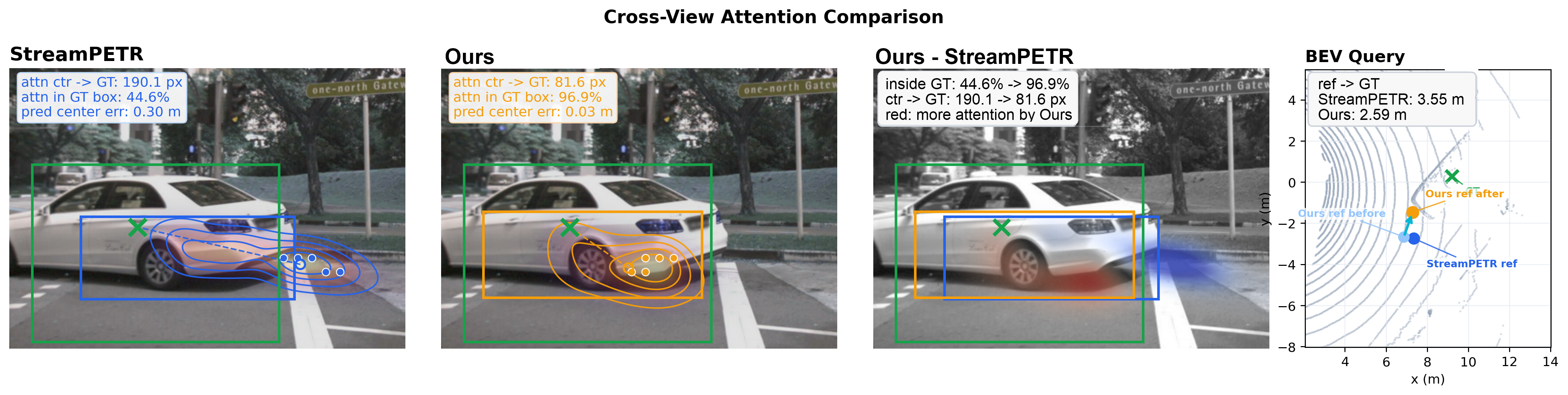}
  \caption{Cross-view attention analysis before and after query-state advancement. StreamPETR assigns substantial attention to lagging spatial regions, whereas KOS shifts the attention toward the current object region. The difference map visualizes attention increased by KOS in orange and attention reduced relative to StreamPETR in blue. This improved alignment is accompanied by a lower 3D center localization error.}
  \label{fig:qualitative-attention}
\end{figure*}

\begin{figure*}[!t]
  \centering
  \includegraphics[width=0.88\textwidth,trim=0 40 0 24,clip]{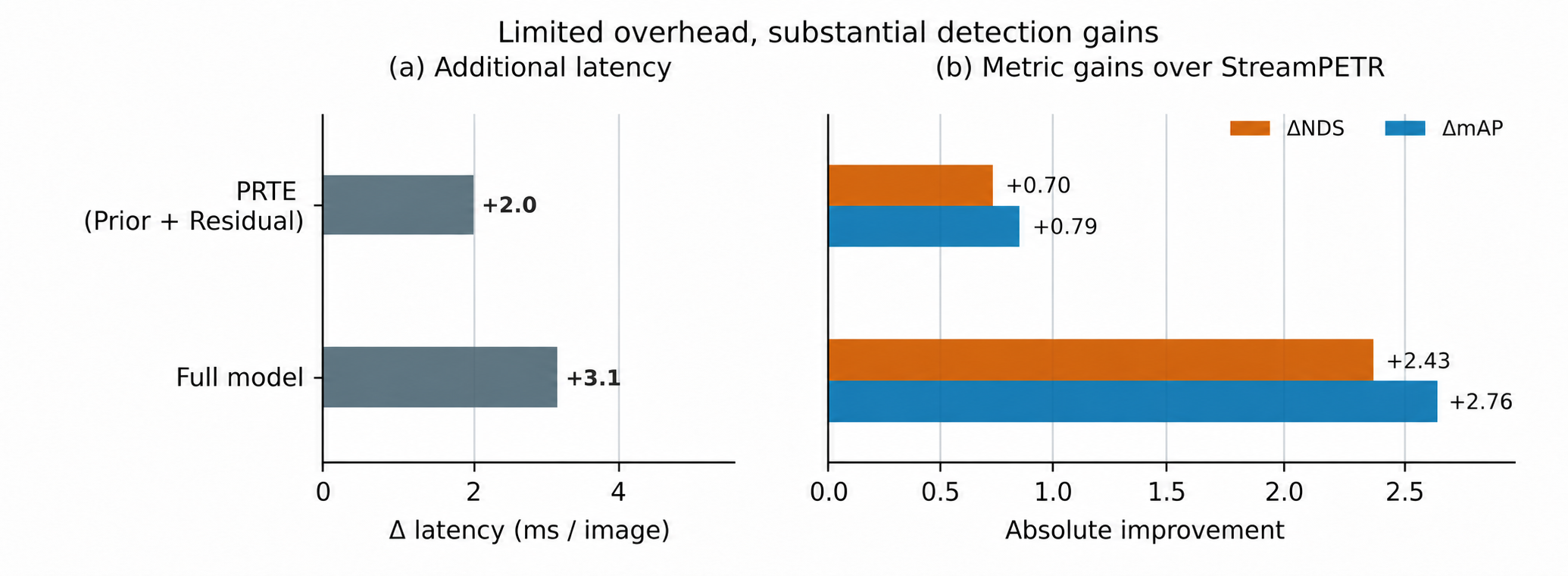}
  \caption{Accuracy--latency trade-off among progressive KOS configurations under the matched StreamPETR setting. The left panel reports the additional inference latency relative to the StreamPETR baseline on an RTX 3080 GPU using 20 warmup and 60 timed nuScenes validation samples. The right panel reports the corresponding NDS and mAP gains. The PRTE--STCU configuration already improves detection with limited additional latency, while the complete KOS model achieves the best overall accuracy with a small query-level overhead.}
  \label{fig:overhead-vs-gain}
\end{figure*}

\subsection{Motion-Specific Analysis}

The official nuScenes metrics aggregate objects with substantially different motion patterns and therefore do not directly reveal whether KOS primarily benefits moving objects. We accordingly divide ground-truth objects into static ($<0.2$ m/s), slow ($0.2$--$2.0$ m/s), and fast ($\geq2.0$ m/s) groups according to their global speeds. Predictions are greedily matched to ground-truth boxes within the same category using a 2 m center-distance threshold. We report matched recall, velocity-vector $\ell_2$ error, and speed-magnitude mean absolute error for diagnostic analysis.

As shown in Table~\ref{tab:motion-diagnostics}, KOS mainly improves the velocity estimation of moving objects. The velocity-vector $\ell_2$ error decreases from 0.5109 to 0.4793 for slow objects and from 1.0999 to 0.9871 for fast objects, with the largest reduction observed in the fast-motion group. In contrast, the static group changes only marginally from 0.0849 to 0.0860. Speed-magnitude error follows a similar pattern, decreasing from 0.3687 to 0.3518 for slow objects and from 0.9417 to 0.8548 for fast objects.

Matched recall changes by no more than 0.94 percentage points across the three motion groups. Therefore, the observed velocity improvement is unlikely to be solely explained by a substantial change in the set of matched detections. The increasing benefit with object speed is consistent with the motivating temporal misalignment problem, since the spatial displacement accumulated over a fixed temporal interval generally becomes larger for faster-moving objects.

Figure~\ref{fig:qualitative-attention} provides complementary mechanism-level evidence. After advancing the propagated query state, KOS shifts cross-view attention toward the current object region, leading to better attention alignment and a smaller 3D localization error.

\subsection{Efficiency Analysis}

We evaluate the efficiency of KOS from both accuracy--latency trade-off and absolute computational cost. Since KOS operates only on propagated object queries without modifying the image backbone or feature pyramid, its additional computation is limited to lightweight query-level operations.

Figure~\ref{fig:overhead-vs-gain} presents the accuracy--latency trade-off among progressive KOS configurations. The PRTE
  configuration already improves NDS and mAP with approximately 2.0 ms additional latency per image. Incorporating the
  corrected-reference routing into the positional and reference-relative regression pathways further improves detection
  performance. The complete KOS configuration achieves gains of 2.43 NDS and 2.76 mAP with only 3.1 ms additional latency. These
  results indicate that explicitly advancing the propagated geometric anchor provides a favorable accuracy--latency trade-off
  without introducing an additional transition-derived velocity head.

Table~\ref{tab:cost-analysis} further reports the absolute computational cost under a separate fixed profiling protocol. The intermediate PRTE--STCU configuration is included to show the progressive cost introduced by the main query-state advancement modules.

\begin{table*}[!t]
  \centering
  \small

  \begin{minipage}[t]{0.56\textwidth}
    \centering
    \setlength{\tabcolsep}{3.6pt}
    \renewcommand{\arraystretch}{1.08}
    \begin{tabular}{@{}lccccc@{}}
      \multicolumn{6}{c}{\textbf{(a) PRTE decomposition}} \\
      \toprule
      Variant
      & NDS $\uparrow$
      & mAP $\uparrow$
      & mATE $\downarrow$
      & mAOE $\downarrow$
      & mAVE $\downarrow$ \\
      \midrule
      StreamPETR
      & 56.47
      & 46.87
      & 0.6122
      & 0.3924
      & \textbf{0.2396} \\

      Velocity--time prior only
      & 56.88
      & \textbf{47.88}
      & 0.6082
      & 0.4034
      & 0.2508 \\

      Learned residual only
      & 56.29
      & 46.85
      & 0.6177
      & 0.3825
      & 0.2620 \\

      Prior + residual
      & \textbf{57.17}
      & 47.66
      & \textbf{0.6049}
      & \textbf{0.3707}
      & 0.2446 \\
      \bottomrule
    \end{tabular}
  \end{minipage}
  \hfill
  \begin{minipage}[t]{0.41\textwidth}
    \centering
    \setlength{\tabcolsep}{4.2pt}
    \renewcommand{\arraystretch}{1.08}
    \begin{tabular}{@{}lccc@{}}
      \multicolumn{4}{c}{\textbf{(b) STCU state updates}} \\
      \toprule
      Variant
      & NDS $\uparrow$
      & mAP $\uparrow$
      & mAVE $\downarrow$ \\
      \midrule
      Reference only
      & 58.50
      & 49.12
      & 0.2406 \\

      Reference + positional
      & 58.79
      & 49.45
      & 0.2377 \\

      Reference + reg. anchor
      & 58.62
      & 49.25
      & 0.2406 \\

      Full STCU
      & \textbf{58.90}
      & \textbf{49.63}
      & \textbf{0.2367} \\
      \bottomrule
    \end{tabular}
  \end{minipage}

  \caption{Ablation studies under the matched StreamPETR configuration. (a) Contributions of the velocity--time prior and
  learned residual in PRTE. (b) Effects of exposing the corrected reference to the positional encoding and reference-relative
  regression pathways.}
  \label{tab:component-routing}
\end{table*}

\begin{table}[!t]
  \centering
  {\small
  \setlength{\tabcolsep}{5.7pt}
  \begin{tabular}{@{}lcccc@{}}
    \toprule
    Method
    & Params
    & Memory
    & Runtime
    & FPS \\
    & (M) $\downarrow$
    & (GB) $\downarrow$
    & (ms) $\downarrow$
    & $\uparrow$ \\
    \midrule
    StreamPETR
    & 82.95
    & 1.34
    & 107.57
    & 9.30 \\
    StreamPETR + PRTE
    & 83.35
    & 1.34
    & 109.32
    & 9.15 \\
    StreamPETR + KOS
    & 83.52
    & 1.34
    & 111.26
    & 8.99 \\
    \bottomrule
  \end{tabular}
  }
  \caption{Absolute computational cost under the matched StreamPETR configuration. Runtime is measured on an RTX 3080 GPU using 10 warmup and 90 timed iterations. Peak memory denotes CUDA reserved memory.}
  \label{tab:cost-analysis}
\end{table}

As shown in Table~\ref{tab:cost-analysis}, PRTE introduces only 0.40M additional parameters and 1.75 ms runtime per image, while the measured peak memory remains unchanged at 1.34 GB. The complete KOS model adds 0.57M parameters and increases the runtime from 107.57 ms to 111.26 ms, corresponding to approximately 3.4\% latency overhead. Its throughput decreases slightly from 9.30 to 8.99 FPS.

The delta-latency results in Figure~\ref{fig:overhead-vs-gain} and the absolute measurements in Table~\ref{tab:cost-analysis} are obtained using different profiling protocols and are therefore not directly interchangeable. Nevertheless, both consistently show that KOS introduces a small query-level overhead relative to its detection improvements.

\subsection{Ablation Studies}

  We conduct controlled ablations to examine two central design choices in KOS: whether the velocity--time prior and learned
  residual are complementary in PRTE, and how the corrected transition should be exposed to the positional and regression
  pathways. The results are summarized in Table~\ref{tab:component-routing}. Panel (a) isolates the prior--residual transition
  estimator, whereas panel (b) studies different corrected-anchor routing choices.

  Table~\ref{tab:component-routing}(a) shows that the velocity--time prior and learned residual play complementary roles. The
  velocity--time prior improves NDS and mAP over the StreamPETR baseline, but produces worse mAOE and mAVE, indicating that
  constant-velocity propagation alone cannot fully describe query-dependent motion. The learned residual alone is also
  insufficient: without a stable kinematic anchor, it produces the largest mATE and mAVE among the evaluated variants. Combining
  the prior and residual achieves the best NDS, mATE, and mAOE within this decomposition. The result supports using the
  kinematic prediction as a stable anchor and restricting the learned branch to correcting deviations from that anchor. Since
  Table~\ref{tab:component-routing}(a) does not independently isolate uncertainty modulation, it should not be interpreted as a
  standalone validation of the uncertainty head.

  Table~\ref{tab:component-routing}(b) shows that explicitly advancing the propagated reference is already effective, reaching
  58.50 NDS and 49.12 mAP. Regenerating the positional representation from the corrected reference further improves NDS to 58.79
  and reduces mAVE to 0.2377. Making the corrected reference available to the reference-relative regression pathway provides
  complementary improvements in NDS and mAP. The complete corrected-anchor routing obtains the best overall result, reaching
  58.90 NDS, 49.63 mAP, and 0.2367 mAVE.

  Importantly, the revised formulation does not interpret the regression route as adding an unconstrained displacement
  projection to a cached regression feature. Instead, the corrected reference serves as the common center anchor used by feature
  sampling, positional encoding, and reference-relative box regression. The ablations therefore support coordinated use of a
  corrected geometric anchor, rather than claiming that independently updated latent states are mathematically identical.

\section{Limitations}

  KOS relies on the quality of temporal association and the stored historical velocity. A single planar velocity does not
  explicitly represent acceleration or turning, so abrupt maneuvers and long temporal gaps can weaken the kinematic prior.
  Uncertainty modulation can attenuate an unreliable learned residual, but it cannot recover an incorrect object identity or a
  strongly biased velocity estimate. Moreover, the supervised transition includes both physical displacement and historical
  localization correction, and should therefore not be interpreted as an exact object trajectory. Current validation focuses on
  sparse query-based detectors and short-horizon propagation; dense temporal memories and longer recurrent horizons remain to be
  studied.

  \section{Conclusion}

 We presented KOS, a lightweight query-transition correction framework for sparse temporal camera-only 3D detection. PRTE
  combines a coordinate-aligned velocity--time prior with a bounded learned residual and modulates only the residual according
  to predictive uncertainty, allowing unreliable estimates to fall back to the kinematic prior. STCU then advances the ego-
  aligned reference, reconstructs its positional representation, and supplies the corrected reference as the common anchor for
  feature sampling and reference-relative center regression. This design closes the recurrent query-state transition without
  introducing an independent historical regression state or a transition-derived velocity head. Under matched StreamPETR settings, KOS improves detection accuracy with limited query-level overhead. Motion-specific
  diagnostics show larger velocity-error reductions for moving objects, while additional host and benchmark evaluations indicate
  broader applicability. KOS does not recover an exact physical trajectory; instead, it provides the current decoder with a
  geometrically consistent and explicitly supervised historical anchor. Future work may incorporate longer motion histories and
  structured motion priors for abrupt maneuvers and extended temporal intervals.

\clearpage
\section*{Supplementary Material}
\setcounter{secnumdepth}{2}
\setcounter{section}{0}
\setcounter{subsection}{0}
\setcounter{equation}{0}
\setcounter{table}{0}
\setcounter{figure}{0}
\renewcommand{\thesection}{S\arabic{section}}
\renewcommand{\thesubsection}{S\arabic{section}.\arabic{subsection}}
\renewcommand{\theequation}{S\arabic{equation}}
\renewcommand{\thetable}{S\arabic{table}}
\renewcommand{\thefigure}{S\arabic{figure}}
This appendix provides implementation, optimization, training, evaluation,
and reproducibility details for KOS.  The method definition and controlled
validation claims remain those in the main paper.  The descriptions below make
the StreamPETR integration explicit and do not introduce an auxiliary
transition branch, a cached regression feature, or a transition-derived
velocity head.  The additional test-set comparison is reported only as broader
benchmark context.

\section{Implementation Details}

\subsection{Host Configuration and State Boundary}

The controlled nuScenes experiments use StreamPETR~\citep{wang2023streampetr}
with a VoVNet-99 backbone, a CPFPN neck, $320\times800$ images, 644 object
queries, a memory length of 1024, 256 propagated queries, and 24 training
epochs.  Baseline and KOS share all non-KOS settings and the evaluation
protocol.  KOS acts only on valid propagated queries; newly initialized and
first-frame pseudo queries receive no KOS update or loss.

The recurrent memory stores a detached semantic query feature, a metric 3D
reference, a planar velocity, and a time stamp.  Positional features and
regression features are not independently cached.  At retrieval, the
historical reference is transformed into the current ego frame using rotation
and translation.  The planar velocity is transformed with the corresponding
$2\times2$ rotation block only.  The implementation derives this current-frame
velocity without overwriting the source-frame vector in memory, so older
entries can be transformed from their own source frame at later retrievals.

\begin{center}
  \centering
  \resizebox{\columnwidth}{!}{%
  \begin{tabular}{@{}lll@{}}
    \toprule
    State & Cached & Current-frame operation \\
    \midrule
    Semantic feature $\mathbf q$ & yes, detached & supplied to PRTE/decoder \\
    Metric reference $\mathbf p$ & yes, detached & rotation and translation \\
    Planar velocity $\mathbf v$ & yes, detached & planar rotation only \\
    Memory age $\Delta t$ & time stamp & positive elapsed interval \\
    Positional representation & no & rebuilt from corrected reference \\
    Regression feature & no & produced by current decoder \\
    \bottomrule
  \end{tabular}
  }
  \captionof{table}{Cached and derived states in the StreamPETR integration.}
  \label{tab:supp-state-boundary}
\end{center}

\subsection{PRTE Realization}

The query, normalized planar velocity, and normalized positive memory age are
encoded separately and concatenated to form the motion representation.  The
velocity and time encodings use the same Fourier encoding operator as the host
implementation.  A residual head produces $\mathbf u$, a scalar head produces
the bounded magnitude, and an uncertainty head produces coordinate-wise
bounded log variance.  The implementation follows

\begin{equation}
\begin{aligned}
\mathbf d_{\mathrm{res}}
&=\frac{\mathbf u}{\max(\lVert\mathbf u\rVert_2,\epsilon)},\\
s&=s_{\max}\operatorname{sigmoid}(a_s),\\
\boldsymbol\ell
&=\ell_{\min}+(\ell_{\max}-\ell_{\min})
  \operatorname{sigmoid}(\mathbf a_{\ell}),\\
\boldsymbol\gamma
&=\frac{\tau^2}{\tau^2+\exp(\boldsymbol\ell)},\\
\boldsymbol\delta
&=\boldsymbol\delta_{\mathrm{kin}}
  +\boldsymbol\gamma\odot(s\mathbf d_{\mathrm{res}}).
\end{aligned}
\end{equation}

Thus, uncertainty modulates only the learned correction.  It never scales the
kinematic prior.  There is no component-wise clipping of the final transition.
The fixed implementation constants are listed in
Table~\ref{tab:supp-prte-constants}.

\begin{center}
  \centering
  \resizebox{\columnwidth}{!}{%
  \begin{tabular}{@{}lccl@{}}
    \toprule
    Symbol & Configuration field & Value & Role \\
    \midrule
    $v_0$ & \texttt{velocity\_normalizer} & 1.0 & velocity normalization \\
    $t_0$ & \texttt{time\_normalizer} & 1.0 & time normalization \\
    $s_{\max}$ & \texttt{residual\_scale\_max} & 50.0 & residual magnitude bound \\
    $\ell_{\min}$ & \texttt{log\_variance\_bounds[0]} & $-10.0$ & log-variance lower bound \\
    $\ell_{\max}$ & \texttt{log\_variance\_bounds[1]} & 10.0 & log-variance upper bound \\
    $\tau$ & \texttt{reliability\_tau} & 1.0 & reliability scale \\
    $\epsilon$ & \texttt{direction\_epsilon} & $10^{-6}$ & direction normalization \\
    \bottomrule
  \end{tabular}
  }
  \captionof{table}{Fixed constants used by the StreamPETR configuration.}
  \label{tab:supp-prte-constants}
\end{center}

\paragraph{Network architecture.}
The PRTE uses six logarithmically spaced Fourier frequency bands
$\{2^0,2^1,\ldots,2^5\}$ without concatenating the unencoded input.  The
normalized planar velocity therefore produces a 24-dimensional encoding, and
the normalized scalar memory age produces a 12-dimensional encoding.  The
256-dimensional historical query, velocity encoding, and time encoding are
projected to 256, 64, and 64 dimensions, respectively, and concatenated into a
384-dimensional per-query motion feature.  All layers are shared across
propagated queries; PRTE adds no attention or recurrent layer.

Let $\mathrm{L}(a,b)$ denote a linear layer from dimension $a$ to $b$.  The
query encoder is $\mathrm{L}(256,256)$--LayerNorm--GELU.  The velocity encoder
is $\mathrm{L}(24,64)$--GELU--$\mathrm{L}(64,64)$, and the time encoder is
$\mathrm{L}(12,64)$--GELU--$\mathrm{L}(64,64)$.  The concatenated
384-dimensional feature is supplied to three heads.  The residual head is
$\mathrm{L}(384,256)$--LayerNorm--GELU--$\mathrm{L}(256,128)$--GELU--
$\mathrm{L}(128,3)$; the scale head is
$\mathrm{L}(384,128)$--GELU--$\mathrm{L}(128,1)$; and the uncertainty head is
$\mathrm{L}(384,128)$--GELU--$\mathrm{L}(128,64)$--GELU--
$\mathrm{L}(64,3)$.  The three-dimensional outputs correspond to metric
$x$, $y$, and $z$ coordinates.

The residual head and scale head are initialized so that the initial residual
vector is zero and the initial magnitude ratio is 0.1.  The uncertainty logit
is initialized to zero, which maps to the midpoint of the bounded log-variance
interval.  Prior-only ablations instantiate no residual or uncertainty heads.

\subsection{Shared-Transition Coherent Update}

For the first 256 valid propagated queries, STCU forms the corrected metric
reference

\begin{equation}
\widehat{\mathbf p}_t=\widetilde{\mathbf p}_t+\boldsymbol\delta_t.
\end{equation}

The corrected reference is normalized by the host point-cloud range and passed
through the original positional encoder.  Ego-pose and time conditioning are
then applied by the host motion-aware normalization layers, and the resulting
positional query is supplied to the temporal decoder.  In parallel, the
corrected reference is appended to the host reference-point tensor and is used
as the anchor for the original reference-relative center regression.
Consequently, KOS does not pass a separate raw reference tensor into the
transformer, add a transition embedding to an old positional feature, or inject
a transition projection into the decoder output.  Box dimensions, orientation,
and instantaneous velocity remain predictions of the original host head.

STCU reuses the host query embedding, ego-motion and time conditioning,
temporal decoder, and regression branch.  Its role is to keep the updated
reference coherent across positional encoding and center regression, without
introducing a separate transition-derived velocity head or cached regression
state.

After decoder refinement, the top-$K$ predictions selected by confidence write
their detached query features, metric references, planar velocities, and zero
age back to memory.  Positional and regression representations are reconstructed
at the next retrieval.

\section{Optimization Details}

\subsection{Matched and Unmatched Propagated Queries}

The standard Hungarian assignment used by StreamPETR is performed on the
current decoder outputs.  Let a propagated positive index refer to a matched
query in the appended block of 256 propagated queries.  Invalid historical
queries are removed before constructing KOS targets.  For every remaining
matched query, the target transition is the current matched ground-truth center
minus the detached ego-aligned reference before KOS.  The residual target
subtracts the detached kinematic prior from this transition target.

The heteroscedastic NLL supervises the ungated scaled residual
$s\mathbf d_{\mathrm{res}}$, while the final L1 objective supervises the gated
transition $\boldsymbol\delta$.  The likelihood is not clipped, and no separate
uncertainty regularizer is used.  Valid propagated negative indices from the
same assignment form the background set; their gated residual correction is
weakly suppressed.  The three weights are

\begin{equation}
\lambda_{\mathrm{nll}}=0.05,\qquad
\lambda_{\mathrm{final}}=0.01,\qquad
\lambda_{\mathrm{bg}}=0.001.
\end{equation}

All three terms are computed only for the final decoder layer.  Each coordinate
sum is normalized by three times the distributed mean count of its corresponding
query set.  A missing matched or background set contributes zero.  The original
classification, box regression, annotated-velocity, decoder-auxiliary, and
denoising objectives are otherwise unchanged.

\subsection{Implementation Sequence}

For each input frame, the implementation performs the following operations:

\begin{enumerate}
  \item Refresh memory and transform stored references into the current ego
  frame.  Derive current-frame planar velocities using rotation only.
  \item Select the first 256 propagated entries and mask entries without valid
  history.
  \item Compute the velocity--time prior, bounded residual, log variance,
  reliability, and final PRTE transition.
  \item Add the transition to the ego-aligned reference and reconstruct the
  positional representation from the corrected reference.
  \item Run the original temporal decoder with the reconstructed positional
  query, then use the corrected reference as the center anchor for the
  reference-relative box head.
  \item During training, construct residual, final-transition, and background
  targets from the final-layer Hungarian assignment.
  \item Write the detached top-$K$ current predictions back to memory.
\end{enumerate}

\section{Training and Reproduction Protocol}

\subsection{Environment and Optimization}

The software environment and dependencies follow the official StreamPETR
implementation.  The controlled runs use two NVIDIA RTX 3080 GPUs with two
samples per GPU and dynamic FP16 loss scaling.

\begin{table}[ht]
  \centering
  \small
  \setlength{\tabcolsep}{5.0pt}
  \begin{tabular}{@{}ll@{}}
    \toprule
    Setting & Value \\
    \midrule
    Optimizer & AdamW \\
    Learning rate & $1\times10^{-4}$ \\
    Backbone LR multiplier & 0.1 \\
    Weight decay & 0.01 \\
    Schedule & cosine annealing, 24 epochs \\
    Warmup & linear, 500 iterations, ratio $1/3$ \\
    Minimum LR ratio & $10^{-3}$ \\
    Gradient clipping & L2 norm 35 \\
    Batch size & 2/GPU, 4 total \\
    Iterations per epoch & 7032 \\
    Maximum iterations & 168768 \\
    Random seed & 0 \\
    Sequence split number & 2 \\
    Image augmentation & resize, crop, flip, global rotation/scale \\
    Global rotation range & $[-0.3925,0.3925]$ radians \\
    Global scale range & $[0.95,1.05]$ \\
    \bottomrule
  \end{tabular}
  \caption{Controlled StreamPETR training settings.}
  \label{tab:supp-training}
\end{table}

The image backbone is initialized from the public remapped FCOS3D VoVNet-99
checkpoint.  Validation is run once per epoch, and checkpoint selection uses
validation NDS.  Every quantitative row in the main paper is from one selected
checkpoint of one training run; metrics are not mixed across checkpoints and
no multi-seed confidence interval is reported.

\section{Evaluation and Profiling Details}

Official nuScenes evaluation reports NDS, mAP, mATE, mASE, mAOE, mAVE, and
mAAE.  The motion-specific diagnostic in the main paper is separate from these
official metrics.  Ground-truth objects are grouped by global speed into static
($<0.2$ m/s), slow ($0.2$--$2.0$ m/s), and fast ($\geq2.0$ m/s) subsets.
Predictions are greedily matched within category using a 2 m center-distance
threshold.  We report recall among these matches, velocity-vector L2 error, and
speed-magnitude mean absolute error.  This analysis localizes motion behavior
and does not replace official detection evaluation.

The main paper reports two timing views.  Additional latency relative to the
StreamPETR baseline is measured on an RTX 3080 using 20 warmup samples followed
by 60 timed nuScenes validation samples.  The absolute cost table uses a
separate protocol with batch size 1, FP16 inference, $320\times800$ inputs, 10
warmup iterations, and 90 timed iterations.  Peak memory is CUDA reserved
memory.  Because the sampling procedures differ, absolute runtime differences
must not be substituted for the reported delta-latency values.

\section{Broader nuScenes Test-Set Context}

Table~\ref{tab:supp-nuscenes-test} places KOS in the broader camera-only
nuScenes test-set landscape under the commonly reported V2-99 setting.  The
methods use different input resolutions, training recipes, and leaderboard
submissions, so this table is contextual rather than a controlled attribution
comparison.  The StreamPETR and KOS rows, however, form a matched pair with the same host,
V2-99 backbone, $640\times1600$ input setting, training recipe, and evaluation
protocol.  Within this controlled pair, KOS improves test-set NDS by 2.1 points
and mAP by 4.2 points over StreamPETR.  These matched test-set results provide
controlled corroboration, while the matched validation experiments in the main
paper remain the primary basis for method attribution.

\begin{table}[t]
  \centering
  \scriptsize
  \setlength{\tabcolsep}{4pt}
  \resizebox{\columnwidth}{!}{%
  \begin{tabular}{@{}lccc@{}}
    \toprule
    Method & Input size & NDS $\uparrow$ & mAP $\uparrow$ \\
    \midrule
    DETR3D~\citep{wang2022detr3d} & $900\times1600$ & 47.9 & 41.2 \\
    MV2D-T~\citep{wang2023mv2d} & $640\times1600$ & 59.6 & 51.1 \\
    BEVFormer~\citep{li2022bevformer} & $900\times1600$ & 56.9 & 48.1 \\
    PETRv2~\citep{liu2023petrv2} & $640\times1600$ & 58.2 & 49.0 \\
    BEVDepth~\citep{li2022bevdepth} & $640\times1600$ & 60.0 & 50.3 \\
    BEVStereo~\citep{li2023bevstereo} & $640\times1600$ & 61.0 & 52.5 \\
    CAPE-T~\citep{xiong2023cape} & $640\times1600$ & 61.0 & 52.5 \\
    FB-BEV~\citep{li2023fbbev} & $640\times1600$ & 62.4 & 53.7 \\
    StreamPETR~\citep{wang2023streampetr} & $640\times1600$ & 63.6 & 55.0 \\
    KOS (StreamPETR host) & $640\times1600$ & \textbf{65.7} & \textbf{59.2} \\
    \bottomrule
  \end{tabular}
  }
  \caption{Broader camera-only comparison on the nuScenes test set
  with V2-99 image backbones.  Cross-method rows are shown as leaderboard
  context and are not fully matched, while the StreamPETR and KOS rows use
  matched host, input, training, and evaluation settings.}
  \label{tab:supp-nuscenes-test}
\end{table}
\FloatBarrier

\section{Scope and Limitations}

The source archive contains the paper-aligned StreamPETR integration
used for the controlled implementation path.  The host-extension and
cross-benchmark results in the main paper provide empirical generalization
evidence, but their host-specific training packages and datasets are not folded
into this StreamPETR source archive.

KOS depends on temporal association and the stored historical velocity.  A
single planar velocity does not explicitly represent acceleration or turning,
so abrupt maneuvers and long time gaps can weaken the kinematic prior.
PRTE processes each propagated query independently and does not explicitly
model interactions among nearby traffic participants or map constraints.
Uncertainty can attenuate the learned residual but cannot recover an incorrect
identity or a strongly biased prior.  The supervised transition contains both
physical displacement and historical localization correction and therefore
must not be interpreted as an exact physical trajectory.

The reported validation values are single-run results without confidence
intervals or formal significance tests.  Latency is hardware- and
implementation-dependent and should be re-profiled on other accelerators.
Checkpoints are not part of the source archive; reproducing the
reported values therefore requires training with the supplied configuration.

\bibliography{references}

\end{document}